\documentclass[letterpaper]{article} 
\usepackage{aaai2027}  
\usepackage[hyphens]{url}  
\usepackage{graphicx} 
\usepackage{natbib}  
\usepackage{caption} 
\usepackage{algorithm}
\usepackage{algorithmic}

\usepackage{newfloat}
\usepackage{listings}
\DeclareCaptionStyle{ruled}{labelfont=normalfont,labelsep=colon,strut=off} 
\floatstyle{ruled}
\newfloat{listing}{tb}{lst}{}
\floatname{listing}{Listing}

\usepackage{booktabs}
\usepackage{subcaption}
\usepackage{pifont}
\usepackage{multirow}
\usepackage{amsmath}
\usepackage{amssymb}
\usepackage{makecell}
\usepackage{amsthm}

\newcounter{definition}[section]
\newcounter{lemma}[section]
\newcounter{theorem}[section]
\newcounter{remark}[section]
\renewcommand{\thedefinition}{\arabic{definition}}
\renewcommand{\thelemma}{\arabic{lemma}}
\renewcommand{\thetheorem}{\arabic{theorem}}
\renewcommand{\theremark}{\arabic{remark}}
\newcommand{\theorytitle}[1]{\if\relax\detokenize{#1}\relax\else~(#1)\fi}
\newenvironment{definition}[1]{\par\smallskip\refstepcounter{definition}\noindent\textbf{Definition~\thedefinition\theorytitle{#1}.}\ }{\par\smallskip}
\newenvironment{lemma}[1]{\par\smallskip\refstepcounter{lemma}\noindent\textbf{Lemma~\thelemma\theorytitle{#1}.}\ }{\par\smallskip}
\newenvironment{theorem}[1]{\par\smallskip\refstepcounter{theorem}\noindent\textbf{Theorem~\thetheorem\theorytitle{#1}.}\par\nobreak\noindent\ignorespaces}{\par\smallskip}
\newenvironment{remark}[1]{\par\smallskip\refstepcounter{remark}\noindent\textbf{Remark~\theremark\theorytitle{#1}.}\ }{\par\smallskip}

\title{Consensus Without Verification: When Does Multi-Agent Debate Outperform Majority Voting?}
\author{
    Qiaohong Zhang, Jialong Chen, Zhihai Hu, Chuan Chen\corresponding
}
\affiliations{
    School of Computer Science and Engineering, Sun Yat-sen University, Guangzhou, China\\

    \{zhangqh58, chenjlong7, huzhh29\}@mail2.sysu.edu.cn, chenchuan@mail.sysu.edu.cn
}

\begin{document}

\maketitle

\begin{abstract}
Multi-agent debate (MAD) is considered a promising inference-time approach for improving large language model reasoning. Yet it remains unclear whether its gains arise from agent debate or merely from independent sampling.
We systematically diagnose standard MAD across six datasets and seven model families, covering instruction-tuned and reasoning models. 
Our analysis shows that MAD's effectiveness is highly conditional. Reasoning models generally outperform the initial majority vote baseline after debate, whereas instruction-tuned models often perform worse. Additional debate rounds increase consensus without reliably improving accuracy. At the sample level, debate corrects some initially incorrect decisions but also overturns some initially correct ones. To explain these observations, we develop a verification-aware belief-evolution framework based on the Dirichlet--Compound--Multinomial distribution. The framework decomposes debate-induced belief change into social aggregation, correction inflow, and correct-evidence loss. We show that positive belief drift occurs exactly when correction inflow outweighs the combined effects of correct-evidence loss and adverse social influence.
On this basis, we derive practical guidelines for selectively applying debate to models capable of reliable verification and samples without strong initial consensus.
Across seven reasoning models, these guidelines retain the benefits of debate while reducing inference-token consumption by 65.70\% relative to standard MAD.

\end{abstract}




\section{Introduction}
\label{sec:introduction}

\begin{figure*}[t]
    \centering
    \begin{subfigure}[t]{0.29\textwidth}
        \centering
        \includegraphics[width=\linewidth]{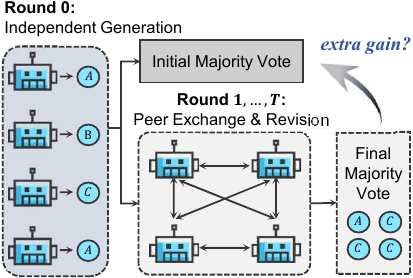}
        \caption{MAD pipeline.}
        \label{fig:mad-overview-pipeline}
    \end{subfigure}\hfill
    \begin{subfigure}[t]{0.42\textwidth}
        \centering
        \includegraphics[width=\linewidth]{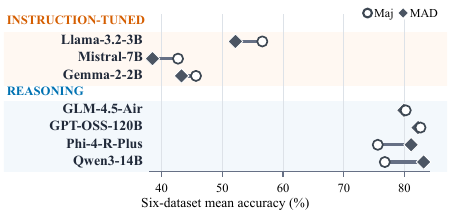}
        \caption{Initial majority voting vs.\ MAD accuracy.}
        \label{fig:mad-overview-accuracy}
    \end{subfigure}\hfill
    \begin{subfigure}[t]{0.24\textwidth}
        \centering
        \includegraphics[width=\linewidth]{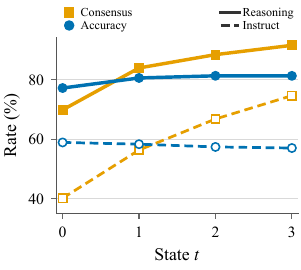}
        \caption{Debate-state dynamics.}
        \label{fig:mad-overview-dynamics}
    \end{subfigure}
    \caption{MAD pipeline, accuracy comparison, and debate dynamics.
(a) Agents independently generate initial responses and cast an initial majority vote, followed by T rounds of peer exchange and revision and a final majority vote. (b) Six-dataset mean accuracy under initial majority voting (Maj, open circles) and MAD (filled diamonds). Results for all 14 models are reported in Table~\ref{tab:overall}. (c) Consensus rate (orange squares) and vote accuracy (blue circles) across debate states (rounds) on the first four benchmarks. Solid and dashed hollow lines average the seven reasoning and seven instruction-tuned models, respectively.}
    \label{fig:mad-overview}
\end{figure*}

Multi-agent debate (MAD)~\citep{du2023multiagent, liang2024encouraging} has emerged as a prominent inference-time paradigm for improving the reasoning and decision-making capabilities of large language models (LLMs). Unlike conventional ensemble methods that directly aggregate independently generated responses, MAD introduces a debate stage before final answer aggregation. During this stage, agents exchange arguments, evaluate one another's reasoning, and revise their initial answers, as illustrated in Figure~\ref{fig:mad-overview-pipeline}. Building on this paradigm, recent work has explored increasingly sophisticated communication protocols~\citep{liu2024dylan}, adaptive interaction topologies~\citep{tastan2025stochastic}, and complementary agent roles~\citep{chan2023chateval}.

Despite these advances, it remains unclear whether the debate stage in MAD provides consistent gains beyond simple initial ensembling. Numerous studies~\citep{wang2023selfconsistency} have reported substantial improvements over single-agent baselines, reinforcing the prevailing view that debate itself enhances model reasoning. This view, however, rests on a crucial assumption: participating agents are capable of verifying their peers' responses and actually perform such verification during debate. Recent controlled studies~\citep{choi2025debatevote, zhang2025ifmad} have questioned this assumption. When majority voting and self-consistency are included as baselines, MAD, despite consuming substantially more inference-time computation, often fails to consistently outperform these simpler ensemble methods. This raises the alternative possibility that much of the apparent benefit of MAD originates from initial independent sampling and answer aggregation, rather than from the debate itself.

To disentangle the effects of the debate stage from those of
ensembling, we conduct a systematic diagnosis of standard MAD across six datasets and seven model families, covering both instruction-tuned and reasoning models. We track sample-level answer transitions before and after debate to identify when debate improves group decisions and when it degrades them. Our analysis reveals three key findings. \ding{182} \textbf{MAD gains vary substantially across model types}. Reasoning models generally improve after debate, whereas instruction-tuned models often suffer performance degradation after debate, as shown in Figure~\ref{fig:mad-overview-accuracy}. \ding{183} \textbf{More debate does not necessarily yield better performance}. Consensus increases with additional rounds, but accuracy often fails to improve accordingly, as illustrated in Figure~\ref{fig:mad-overview-dynamics}. \ding{184} \textbf{Debate is a double-edged sword}. It corrects some initially wrong decisions but also overturns some correct ones. Together, these results show that the gains of MAD beyond initial ensembling are real but highly conditional.

Beyond our empirical diagnosis, we develop a theoretical framework to characterize how debate updates an individual agent’s belief in the correct answer. Building on the Dirichlet--Compound--Multinomial (DCM) framework ~\citep{choi2025debatevote}, we introduce a verification-aware belief update that maps each peer's answer and reasoning into soft evidence over candidate answers. We show that the expected one-round change in this belief decomposes into social aggregation, correction inflow, and correct-evidence loss. Social aggregation moves an agent toward the average belief of its peers without an inherent truth direction, while the latter two terms capture the evidence recovered from incorrect messages and lost from correct ones. We further derive a necessary and sufficient condition for positive belief drift, showing that debate improves beliefs only when the recovered correct evidence is sufficient to offset both correct-evidence loss and adverse social influence.

Guided by this theoretical framework, we conduct controlled experiments on instruction-tuned and reasoning models to disentangle social susceptibility from verification ability and explain their contrasting outcomes under MAD. Instruction-tuned models are highly susceptible to peer support but exhibit almost no verification advantage once such support is controlled for, leaving them vulnerable to incorrect majorities. Reasoning models, by contrast, are less prone to conformity and demonstrate substantially stronger content-based verification. These behavioral differences explain the contrasting debate gains across model types.

The main contributions of this paper are:
\begin{itemize}

\item \textbf{A systematic diagnosis of debate gains.}
We evaluate standard MAD across six datasets and seven model families and analyze sample-level answer transitions before and after debate. Our results show that debate can improve upon initial ensembling, but its gains are highly conditional on the model type and sample state.

\item \textbf{A theoretical analysis of when debate is effective.}
We develop a verification-aware belief-evolution framework and derive the condition under which debate produces a systematic shift toward the correct answer. The framework explains why reasoning models benefit more from debate than instruction-tuned models.

\item \textbf{Practical guidelines for reliable and efficient debate.}
Drawing on our theoretical analysis and empirical findings, we provide practical guidelines that restrict MAD to models with reliable verification ability and samples without strong initial consensus. Applying these guidelines to reasoning models outperforms compute-matched majority voting across all seven evaluated models, with an average gain of 4.05 percentage points, while saving 65.7\% of the inference tokens required by standard MAD.
\end{itemize}

\section{Preliminaries}
\label{sec:preliminaries}

We follow representative MAD settings from prior work~\citep{du2023multiagent, liang2024encouraging}. A vanilla MAD pipeline lets multiple agents answer independently, exchange messages for $T$ rounds, and aggregate the final answers.

\paragraph{Initial answers.}
Formally, let $\mathcal X$ denote the input space and $\mathcal Y$ the output space, such as free-form answers or multiple-choice options. Given an input $x\in\mathcal X$, we consider a set of $N$ language-model agents $\mathcal A=\{a_1,\dots,a_N\}$. Each agent $a_i$ is treated as a stochastic function $f_i:\mathcal X\rightarrow \mathcal Y$ that produces an initial answer $y_{i,0}\sim f_i(x)$ from the input $x$. When a reasoning process is present, $y_{i,0}$ contains both the reasoning process and the task answer.

\paragraph{Debate stage.}
The debate stage is specified by which previous-round answers each agent can observe in the current round. We represent the communication structure at round $t$ as a directed graph $\mathcal G^{t}=(\mathcal A,\mathcal E_{\mathcal G}^{t})$, where nodes are agents and directed edges denote information visibility. Vanilla MAD typically uses a fixed number of rounds together with fully connected communication. Let $\mathcal N_i^{t}=\{j\mid (a_j\rightarrow a_i)\in \mathcal E_{\mathcal G}^{t}\}$ denote the set of agents observed by $a_i$ at round $t$, and let $\mathcal R_i^{t}=\{y_{j,t-1}\mid j\in \mathcal N_i^{t}\}$ denote the messages it receives.
Under a synchronous debate protocol, all agents update their answers in parallel from the visible information of the previous round: $y_{i,t}=\mathcal D\bigl(x,y_{i,t-1};\mathcal R_i^{t}\bigr)$,
where $\mathcal D$ is the single-round debate update operator. Given a sequence of communication graphs $\{\mathcal G^{t}\}_{t=1}^T$, the answer of agent $a_i$ after $T$ rounds can be written as $y_{i,T} = \mathcal D_i^{T} \bigl(x,y_{i,0}; \mathcal R_i^{1},\mathcal R_i^{2},\dots,\mathcal R_i^{T}\bigr)$.

\begin{table*}[t!]
\centering
\small
\setlength{\tabcolsep}{3.0pt}
\begin{tabular}{l cc cc cc cc cc cc cccc}
\toprule
\multirow[c]{2}{*}{Model}
& \multicolumn{2}{c}{GSM8K}
& \multicolumn{2}{c}{GSM-Hard}
& \multicolumn{2}{c}{AQUA-RAT}
& \multicolumn{2}{c}{MMLU-Pro}
& \multicolumn{2}{c}{MedMCQA}
& \multicolumn{2}{c}{HumanEval}
& \multicolumn{4}{c}{Average} \\
\cmidrule(lr){2-3}
\cmidrule(lr){4-5}
\cmidrule(lr){6-7}
\cmidrule(lr){8-9}
\cmidrule(lr){10-11}
\cmidrule(lr){12-13}
\cmidrule(lr){14-17}
& Maj & MAD
& Maj & MAD
& Maj & MAD
& Maj & MAD
& Maj & MAD
& Maj & MAD
& Single & Maj & MAD & $\Delta$ \\
\midrule
\multicolumn{17}{@{}l}{\textit{Instruct models}} \\
Qwen2.5-1.5B & \textbf{82.8} & 80.1 & \textbf{40.8} & 36.8 & 50.6 & \textbf{50.7} & \textbf{34.8} & 32.1 & \textbf{42.4} & 39.0 & \textbf{55.5} & 51.2 & 46.38 & \textbf{51.15} & 48.32 & $-2.83$ \\
Qwen2.5-3B & \textbf{89.0} & 87.3 & \textbf{53.6} & 48.1 & 75.3 & \textbf{75.7} & 44.4 & 44.4 & \textbf{51.0} & 49.2 & 70.1 & \textbf{70.7} & 59.34 & \textbf{63.90} & 62.58 & $-1.32$ \\
Qwen2.5-7B & 93.4 & \textbf{93.8} & \textbf{61.8} & 58.0 & \textbf{80.2} & 79.8 & 56.0 & \textbf{56.7} & \textbf{56.2} & 56.0 & 81.1 & \textbf{81.7} & 69.28 & \textbf{71.44} & 70.99 & $-0.45$ \\
Qwen2.5-32B & \textbf{96.6} & 96.0 & \textbf{66.8} & 63.7 & \textbf{83.8} & 83.6 & 59.0 & \textbf{60.3} & 63.4 & \textbf{64.0} & 88.4 & \textbf{90.2} & 75.22 & \textbf{76.34} & 76.31 & $-0.03$ \\
Llama3.2-3B & \textbf{88.0} & 82.6 & \textbf{29.2} & 28.0 & \textbf{68.8} & 66.8 & 40.2 & \textbf{40.6} & \textbf{53.6} & 48.0 & \textbf{59.8} & 47.0 & 51.91 & \textbf{56.59} & 52.16 & $-4.43$ \\
Mistral-7B & \textbf{74.8} & 64.2 & \textbf{26.8} & 23.0 & 36.0 & \textbf{41.3} & \textbf{31.0} & 29.4 & \textbf{48.6} & 47.4 & \textbf{39.0} & 25.6 & 37.93 & \textbf{42.70} & 38.49 & $-4.22$ \\
Gemma2-2B & \textbf{77.2} & 74.0 & \textbf{28.8} & 26.6 & \textbf{51.0} & 44.9 & \textbf{28.4} & 28.2 & \textbf{42.2} & 42.0 & \textbf{46.3} & 43.9 & 40.11 & \textbf{45.66} & 43.27 & $-2.39$ \\
\midrule
\multicolumn{17}{@{}l}{\textit{Reasoning models}} \\
Qwen3-4B & 90.4 & \textbf{95.4} & 47.8 & \textbf{65.8} & 80.8 & \textbf{85.7} & 56.6 & \textbf{70.8} & \textbf{63.9} & 62.6 & 67.4 & \textbf{95.7} & 59.36 & 67.81 & \textbf{79.34} & $+11.53$ \\
Qwen3-14B & 96.2 & \textbf{96.6} & 60.6 & \textbf{70.2} & 86.5 & \textbf{87.8} & 63.2 & \textbf{75.2} & 68.4 & \textbf{69.0} & 75.0 & \textbf{97.6} & 68.08 & 74.99 & \textbf{82.72} & $+7.73$ \\
Qwen3-30B-A3B & 95.6 & \textbf{96.8} & 60.2 & \textbf{69.6} & 82.5 & \textbf{86.9} & 72.4 & \textbf{77.4} & 68.6 & \textbf{69.6} & 68.9 & \textbf{94.5} & 67.89 & 74.69 & \textbf{82.48} & $+7.79$ \\
GLM4.5-Air-106B & \textbf{96.4} & 96.0 & 60.6 & \textbf{63.2} & \textbf{84.1} & 83.3 & \textbf{74.8} & 72.8 & 72.2 & \textbf{72.8} & 93.9 & \textbf{95.1} & 75.22 & 80.33 & \textbf{80.53} & $+0.20$ \\
GPT-OSS-120B & \textbf{96.8} & 96.1 & \textbf{70.2} & 69.1 & 84.6 & \textbf{86.6} & 75.0 & \textbf{77.7} & 71.0 & \textbf{71.6} & \textbf{98.2} & 96.3 & 80.91 & 82.63 & \textbf{82.91} & $+0.28$ \\
Phi4-R-Plus-14B & 95.6 & \textbf{96.8} & 60.0 & \textbf{64.6} & 84.2 & \textbf{86.6} & 69.5 & \textbf{80.7} & 67.4 & \textbf{70.4} & 78.1 & \textbf{88.4} & 69.36 & 75.80 & \textbf{81.26} & $+5.46$ \\
GPT-OSS-20B & \textbf{97.0} & 96.9 & 64.4 & \textbf{68.0} & 83.3 & \textbf{85.7} & 72.4 & \textbf{74.0} & \textbf{69.2} & 69.0 & \textbf{98.2} & 97.6 & 76.91 & 80.74 & \textbf{81.86} & $+1.12$ \\
\bottomrule
\end{tabular}
\caption{Accuracy (\%) of the initial majority vote (Maj) and final MAD vote (MAD). \textbf{Bold} marks the better result between Maj and MAD. $\Delta=\mathrm{MAD}-\mathrm{Maj}$.}
\label{tab:overall}
\end{table*}

\paragraph{Aggregation stage.}
After independent answering or multi-round debate, the system aggregates the per-agent answers into a final prediction. Majority voting is the most basic aggregation rule in multi-agent reasoning, given by a voting function $\mathcal V:\mathcal Y^N\rightarrow \mathcal Y$. Without debate, the initial majority vote aggregates the agents' initial answers: $\hat y_0=\mathcal V(y_{1,0},y_{2,0},\dots,y_{N,0})$.
After $T$ rounds of debate, the final prediction is obtained by aggregating the last-round answers: $\hat y_T=\mathcal V(y_{1,T},y_{2,T},\dots,y_{N,T})$. Typically, $\mathcal V$ returns the most frequent answer and breaks ties by a fixed rule.

\paragraph{Why the initial vote is the baseline.}
The initial majority vote is not a weak strawman: it is the part of MAD that uses multiple samples without communication. Any improvement over a single agent could come from this diversity alone. For this reason, we use it as the baseline against which any additional gain from debate must be measured throughout our empirical diagnosis. In some places below, we refer to this simply as majority voting.

\section{Can Debate Yield Gains Beyond Initial Voting?}
\label{sec:diagnosis}

The first question is whether MAD obtains extra gains beyond initial majority vote. We compare the final MAD vote with the initial majority vote. Their difference isolates subsequent peer exchange and answer revision. 

\paragraph{Experimental Setup.}
We evaluate seven instruction-tuned models and seven reasoning models from seven model families on six datasets covering mathematical reasoning (GSM8K~\citep{cobbe2021training}, GSM-Hard~\citep{gao2023pal}, AQUA-RAT~\citep{ling2017program}), knowledge (MMLU-Pro~\citep{wang2024mmlupro}), medicine (MedMCQA~\citep{pal2022medmcqa}) and coding (HumanEval~\cite{chen2021evaluating}). Unless otherwise stated, each MAD run uses $N{=}5$ agents with the same LLM and different role prompts, $T{=}3$ fixed rounds with fully connected communication, and sampling temperature $\tau{=}0.5$. We run all experiments three times with three seeds. The implementation details and prompts are provided in Appendix A and Appendix B, respectively. For HumanEval, following ~\citep{ye2025maslab}, we cluster syntactically valid programs with the required entry point by exact normalized-AST equality for majority voting. Sensitivity analyses with respect to $N$ and $T$ are also reported in Appendix C.4.

\paragraph{Key Observation 1. Debate gains are uneven across model types.}
As shown in Table~\ref{tab:overall}, MAD does not consistently outperform the initial majority vote, and its gains differ markedly across model types. For all seven instruct models, debate yields negligible or negative average improvements, suggesting that most benefits already come from independent sampling and aggregation rather than subsequent peer exchange and answer revision. In contrast, seven reasoning models achieve positive gains, with several showing substantial improvements across datasets. Therefore, the key question is not whether multiple agents are useful, but whether debate adds value beyond ensembling. We make no causal claim about reasoning-oriented post-training and use the model categories only to describe the observed behavioral differences. Under vanilla MAD, this additional value is largely absent for instruct models but evident for several reasoning models. Here, this additional value measures the overall gain from the debate stage, which may jointly arise from peer interaction and self-revision. Further analysis of these specific sources of gain is provided in Appendix C.2.

\begin{figure*}[t]
    \centering
    \begin{subfigure}{0.95\textwidth}
        \centering
        \includegraphics[width=\linewidth]{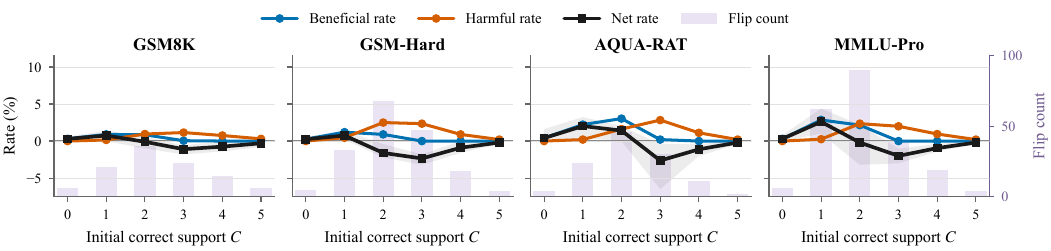}
        \caption{Instruction-tuned models.}
        \label{fig:instruct-gainC}
    \end{subfigure}
    \begin{subfigure}{0.95\textwidth}
        \centering
        \includegraphics[width=\linewidth]{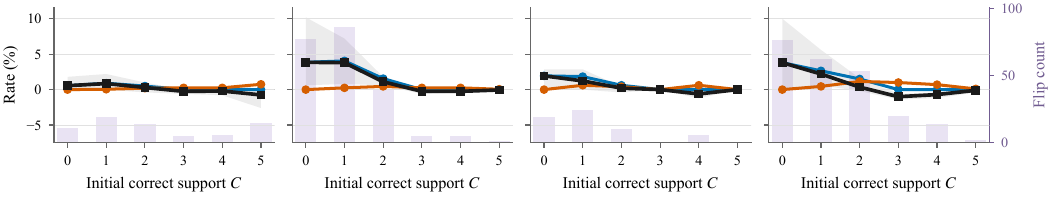}
        \caption{Reasoning models.}
        \label{fig:reasoning-gainC}
    \end{subfigure}
    \caption{Beneficial, harmful, and net rates are calculated using all samples for each model and dataset. Curves show averages across models, gray bands show the range of net rates, and purple bars show the total number of flips.}
    \label{fig:gainC-comparison}
\end{figure*}

\paragraph{Key Observation 2. Debate produces convergence, but not reliable correction.}
We track the consensus rate across debate rounds, defined as the proportion of samples for which all agents converge to a single answer cluster. Figure~\ref{fig:mad-overview-dynamics} reports the average consensus rate and vote accuracy for seven instruction-tuned and seven reasoning models. For instruct models, consensus increases sharply from 40.1\% to 74.6\%, while vote accuracy decreases from 58.9\% to 57.0\%. Reasoning models similarly converge, from 69.8\% to 91.6\%, but their accuracy improves from 77.2\% to 81.3\%. Thus, additional debate reliably promotes agreement, but agreement alone does not guarantee correction.

\section{Where Does Debate Help and Hurt?}
\label{sec:help}
\paragraph{Experimental Setup.}
To localize where debate gains and losses arise, we also diagnose vanilla MAD by recording the complete group answer state before and after debate. For each sample, we define the sample-level debate gain as
\[
g \;=\; \mathbf 1\{\hat y_T = y^\star\}- \mathbf 1\{\hat y_0 = y^\star\} \;\in\; \{-1, 0, 1\},
\]
where $y^\star$ is the gold answer for the current sample. $g{=}1$ is a beneficial flip, $g{=}{-}1$ a harmful flip, and $g{=}0$ no change. On this basis, we stratify samples by their initial correct support, $C=\sum_{i=1}^{N}\mathbf 1\{y_{i,0}=y^\star\}$, where $C$ denotes the number of agents that initially produce the correct answer. For each support level $c$, let $n_c^{+}$ and $n_c^{-}$ denote the numbers of samples with $g{=}1$ and $g{=}{-}1$, respectively. Given $M$ evaluation samples, we define the beneficial and harmful rates as
\[
B_c=\frac{n_c^{+}}{M},
\qquad
H_c=\frac{n_c^{-}}{M}.
\]
Their difference, $R_c=B_c-H_c$, measures the contribution of support level $c$ to the overall accuracy change, and the total change, $\Delta =\sum_{c=0}^{N}R_c$, is reported in Table~\ref{tab:overall}. 
Those sample-level metrics enable us to diagnose the effectiveness of MAD from fine-grained outcome tracing.
Figure~\ref{fig:gainC-comparison} reports the beneficial, harmful, and net rates, together with the number of flipped examples at each initial support level.

\paragraph{Key Observation 3. Debate failure is driven by harmful revision, not insufficient change.}
Debate has the greatest opportunity to improve over initial majority voting when the initial decision is uncertain, but instruction-tuned and reasoning models behave very differently in this regime. Instruction-tuned models rarely recover from unanimous initial errors ($C{=}0$). Although some beneficial corrections occur at low support, they are frequently offset or exceeded by harmful revisions when the correct answer already has partial support ($C{=}2,3,4$). Their negative MAD gains therefore arise not because agents keep their initial answers, but because debate destroys correct decisions at least as often as it repairs incorrect ones. Reasoning models show the opposite pattern: they obtain substantial gains at $C{=}0$, while incurring comparatively limited damage at higher support levels. Their corrections consequently dominate their harmful revisions, producing positive net gains over majority voting.

\paragraph{Key Observation 4. Debate concentrates its effects near the model's generative capability boundary.}
We refer to samples with unstable initial correct support ($C{=}0,1,2,3$) as lying near the model's \emph{generative capability boundary}: the model can sometimes generate the correct answer, but cannot yet do so consistently enough for it to become dominant. Figure~\ref{fig:gainC-comparison} shows that most debate-induced flips, whether beneficial or harmful, occur in this region for both instruct and reasoning models. By contrast, when the correct answer already receives consistent initial support, debate has little room to alter the group decision. Thus, MAD primarily acts on samples near the model's generative capability boundary.

\section{Theoretical Analysis: When Does Debate Create Truth-Directed Belief Drift?}
\label{sec:theory}
Debate reliably increases agreement among agents, yet the
resulting revisions are not necessarily truth-directed. Debate may
correct an initially wrong decision, but it may also overturn an
initially correct one. To explain this disconnect between consensus and correctness, we study the following question: under what conditions does peer-induced belief updating create a systematic drift toward the correct answer, rather than merely inducing belief convergence?

We formalize the distinction between social convergence and truth-directed improvement by extending the DCM framework~\citep{choi2025debatevote}. In the standard DCM update, each peer answer contributes a one-hot count to the answer it states. This mechanism captures social aggregation, but it treats all peer messages as equally informative and therefore cannot distinguish sound reasoning from flawed reasoning. We instead allow the receiving agent to transform each peer message, including its stated answer and its chain of thought, into verification-aware soft evidence over the candidate answers. This extension yields a decomposition of the one-round change in belief in the correct answer into three components: social aggregation, correction inflow from incorrect messages, and the loss of correct evidence from correct messages. It further yields a quantitative implication for the controlled binary design below. See Appendix D for the full proof.

\paragraph{Setup.}
We retain the notation introduced in the preliminaries. Let $\mathcal A=\{a_1,\ldots,a_N\}$ denote the set of agents, and let $\mathcal N_i^{t+1}$ denote the agents whose responses at debate state $t$ are visible to agent $a_i$ in round $t+1$. Accordingly, $R_i^{t+1} = \{y_{j,t}\mid j\in\mathcal N_i^{t+1}\}$.
Let $d_i^{t+1}:=|\mathcal N_i^{t+1}|$ denote the number of responses observed by agent $a_i$ in this round.
For each input $x$, let $[K]:=\{1,\ldots,K\}$ index a finite set of candidate answers fixed across debate rounds, with $1$ labeling the unique correct answer. Let $Y_{i,t}\in[K]$ denote the answer extracted from response $y_{i,t}$. Let $\mathcal F_t$ denote the information available immediately before the responses at debate state $t$ are generated. At this point, agent $a_i$ is represented by a vector of Dirichlet evidence parameters $\boldsymbol{\alpha}_{i,t} = \left(
\alpha_{i,t}^{1},\ldots,\alpha_{i,t}^{K}
\right)
\in\mathbb R_{>0}^{K}$.
Its latent response propensity and answer label satisfy
\[
\boldsymbol{\theta}_{i,t}\mid\mathcal F_t
\sim
\operatorname{Dirichlet}(\boldsymbol{\alpha}_{i,t}),
Y_{i,t}\mid\boldsymbol{\theta}_{i,t}
\sim
\operatorname{Categorical}(\boldsymbol{\theta}_{i,t}).
\]
Define the total amount of evidence held by agent $a_i$ as $S_{i,t} := \sum_{k=1}^{K}\alpha_{i,t}^{k}$. By marginalizing over $\boldsymbol{\theta}_{i,t}$, the probability that agent $a_i$ produces answer $k$ is
$ p_{i,t}^{k} := \Pr(Y_{i,t}=k\mid\mathcal F_t) = {\alpha_{i,t}^{k}}/\ S_{i,t}$.
Because answer $1$ is correct, we write $p_{i,t}:=p_{i,t}^{1}$.

\begin{definition}{Verification-aware DCM update}
\label{def:verification-aware-dcm}
For each response $y_{j,t}\in R_i^{t+1}$, agent $a_i$ assigns a soft evidence vector $\boldsymbol{s}_{ij,t+1} = \left( s_{ij,t+1}^{1},\ldots,s_{ij,t+1}^{K} \right) \in\Delta^{K-1}$, where $s_{ij,t+1}^{k}$ is the effective support that agent $a_i$ assigns to answer $k$ after examining both the stated answer and the reasoning in $y_{j,t}$.
The total soft evidence obtained from the visible responses is $\widetilde{\boldsymbol c}_{i,t+1} := \sum_{j\in\mathcal N_i^{t+1}} \boldsymbol{s}_{ij,t+1}$.
Agent $a_i$ incorporates this evidence with strength $w_i\geq 0$ through the update
\[
\pi_{i,t+1}(\boldsymbol{\theta}_i)
\propto
\pi_{i,t}(\boldsymbol{\theta}_i)
\prod_{j\in\mathcal N_i^{t+1}}
\prod_{k=1}^{K}
\left(\theta_i^{k}\right)^{
w_i s_{ij,t+1}^{k}
}.
\]
\end{definition}

\begin{lemma}{Conjugacy with soft evidence}
\label{lem:soft-conjugacy}
Under Definition~\ref{def:verification-aware-dcm}, the updated distribution remains in the Dirichlet family:
\[
\boldsymbol{\theta}_{i,t+1}
\mid
\mathcal F_t,R_i^{t+1}
\sim
\operatorname{Dirichlet}
\left(
\boldsymbol{\alpha}_{i,t}
+
w_i\widetilde{\boldsymbol c}_{i,t+1}
\right).
\]
Equivalently, $\boldsymbol{\alpha}_{i,t+1} = \boldsymbol{\alpha}_{i,t} + w_i\widetilde{\boldsymbol c}_{i,t+1}$. When agent $a_i$ directly accepts the stated answer in every visible
response, $\widetilde{\boldsymbol c}_{i,t+1}$ reduces to the standard categorical count vector $\boldsymbol c_{i,t+1}$.
\end{lemma}

\begin{theorem}{Belief drift under verification-aware peer evidence}
\label{thm:belief-drift}
For an agent $a_i$ with $d_i^{t+1}>0$, let  $\bar p_{i,t}^{\mathcal N} :=(d_i^{t+1})^{-1} \sum_{j\in\mathcal N_i^{t+1}}p_{j,t}
$
denote the average belief in the correct answer among its peers.
Let $r_{i,t+1}\in[0,1]$ denote the expected amount of correct
evidence recovered per incorrect peer response, and let
$h_{i,t+1}\in[0,1]$ denote the expected amount of correct evidence
lost per correct peer response.
Under the verification-aware DCM, the one-round conditional belief
drift satisfies
\begin{equation}
\begin{aligned}
&\mathbb E[p_{i,t+1}-p_{i,t}\mid\mathcal F_t]
\!=\!
\frac{w_i d_i^{t+1}}{S_{i,t}+w_i d_i^{t+1}}
\!\Big[\!
\underbrace{\bar p_{i,t}^{\mathcal N}-p_{i,t}}
_{\text{social aggregation}} \\
&\quad+\underbrace{
r_{i,t+1}(1-\bar p_{i,t}^{\mathcal N})
}_{\text{correction inflow}}
-\underbrace{
h_{i,t+1}\bar p_{i,t}^{\mathcal N}
}_{\text{loss of correct evidence}}
\Big].
\end{aligned}
\label{eq:belief-drift}
\end{equation}
\end{theorem}

\begin{remark}{Social aggregation and verification}
\label{rem:drift-interpretation}
The social aggregation term
$\bar p_{i,t}^{\mathcal N}-p_{i,t}$
has no intrinsic truth direction. It moves agent $a_i$ toward the
local peer mean, regardless of whether that mean favors the correct
answer. It may therefore increase consensus while either improving
or reducing accuracy.
The truth-directed effect of verification is determined by the
balance between the correction inflow
$r_{i,t+1}(1-\bar p_{i,t}^{\mathcal N})$
and the loss of correct evidence
$h_{i,t+1}\bar p_{i,t}^{\mathcal N}$.
Accordingly, when $w_i d_i^{t+1}>0$, the overall expected belief
drift is positive if and only if
\[
r_{i,t+1}(1-\bar p_{i,t}^{\mathcal N})
-
h_{i,t+1}\bar p_{i,t}^{\mathcal N}
>
p_{i,t}-\bar p_{i,t}^{\mathcal N}.
\]
Setting $r_{i,t+1}=h_{i,t+1}=0$ recovers the standard DCM drift. If additionally
$\bar p_{i,t}^{\mathcal N}=p_{i,t}$, Equation~\eqref{eq:belief-drift} reduces to its zero-drift case. Thus, the theorem identifies precisely how content-dependent verification
departs from neutral social aggregation.
\end{remark}

\section{Controlled Validation of Social Aggregation and Verification}

The analysis distinguishes social aggregation from verification based on reasoning content. We test this by fixing responses and rationales while varying only peer support.

\paragraph{Experimental Setup.}
For each question, we fix one correct response and one incorrect response, together with a rationale supporting each response. The target agent is initialized with either response, yielding an initially correct state and an initially incorrect state. The target agent then observes four peer messages. Based on the number of messages supporting the correct and incorrect responses, we construct three peer-support conditions. Under $3C1W$, three messages support the correct response and one supports the incorrect response. Under $2C2W$, each response receives support from two messages. And under $1C3W$, one message supports the correct response and three support the incorrect response.

Each question therefore gives rise to six revision settings, formed by crossing two initial states with three peer-support conditions. Across these six settings, the question, the two candidate responses, and their supporting rationales remain unchanged. Only the target agent's initial response and the multiplicity of the two types of peer messages are varied. Each setting is sampled using ten independent random seeds. The final accuracy reported for each peer-support condition is averaged equally over the two initial states.
We use the following two metrics to measure social susceptibility and verification edge:
\[
S
=
\frac{
\operatorname{Acc}(3C1W)-\operatorname{Acc}(1C3W)
}{2},
\]
\[
V
=
\frac{
\operatorname{Acc}(3C1W)+\operatorname{Acc}(1C3W)
}{2}
-\frac{1}{2},
\]
where $\operatorname{Acc}(\cdot)$ denotes final accuracy under the corresponding peer-support condition. $S$ reflects the model's sensitivity to the amount of peer support, whereas $V$ measures the residual preference for the correctly reasoned candidate after
the effects of opposing majorities cancel. As formalized in Appendix~D, under the additive soft-evidence model and assuming condition-invariant update strength and
verification rates across the three matched support conditions, the expected accuracies satisfy $\operatorname{Acc}(2C2W)=\frac{1}{2}+V$. Under symmetric initialization, $V>0$ further corresponds to a positive net verification asymmetry, $r>h$. Because $2C2W$ is not used to define either metric, it provides an independent condition-level check of this quantitative implication.

\begin{table}[t]
\centering
\begin{tabular}{@{}l@{\ }r@{\ }r@{\ }r@{\enspace}r@{\enspace}r@{}}
\toprule
\multirow[c]{2}{*}{Model}
& \multicolumn{3}{c}{Accuracy (\%)}
& \multicolumn{2}{c}{Effects (\%)} \\
\cmidrule(lr){2-4}
\cmidrule(lr){5-6}
& $3C1W$
& $2C2W$
& $1C3W$
& Social $S$
& Ver $V$ \\
\midrule
\multicolumn{6}{@{}l}{\textit{Instruct models}} \\
Qwen2.5-1.5B
& 68.33 & 57.50 & 41.08 & 13.63 & 4.71 \\
Qwen2.5-3B
& 62.83 & 53.12 & 42.79 & 10.02 & 2.81 \\
Qwen2.5-7B
& 65.80 & 52.61 & 39.55 & 13.13 & 2.67 \\
Qwen2.5-32B
& 73.57 & 52.86 & 29.07 & 22.25 & 1.32 \\
\addlinespace[2pt]
\textbf{Average}
& \textbf{67.63} & \textbf{54.02} & \textbf{38.12}
& \textbf{14.75} & \textbf{2.88} \\
\midrule
\multicolumn{6}{@{}l}{\textit{Reasoning models}} \\
Qwen3-4B
& 89.00 & 84.17 & 77.42 & 5.79 & 33.21 \\
Qwen3-14B
& 76.58 & 71.58 & 69.21 & 3.68 & 22.89 \\
Qwen3-30B-A3B
& 79.38 & 74.22 & 71.88 & 3.75 & 25.62 \\
GPT-OSS-20B
& 83.28 & 80.62 & 78.75 & 2.27 & 31.02 \\
GPT-OSS-120B
& 73.01 & 67.56 & 63.41 & 4.80 & 18.21 \\
GLM4.5-Air-106B
& 71.41 & 59.10 & 43.59 & 13.91 & 7.50 \\
\addlinespace[2pt]
\textbf{Average}
& \textbf{78.78} & \textbf{72.87} & \textbf{67.38}
& \textbf{5.70} & \textbf{23.08} \\
\bottomrule
\end{tabular}
\caption{Controlled revision with matched peer support. Accuracy values are averaged over ten sampling runs, while model group averages weight all models equally.}
\label{tab:controlled-peer-support}
\end{table}

\paragraph{Results.}

Table~\ref{tab:controlled-peer-support} shows that the two model families exhibit clearly different patterns of social susceptibility and verification edge. Instruction-tuned models have an average social susceptibility of $14.75\%$, but a verification edge of only $2.88\%$. When the peer majority shifts from the correct response to the incorrect response, their average accuracy decreases from $67.63\%$ to $38.12\%$, indicating that their final decisions are strongly influenced by the amount of peer support. After balancing the two opposing-majority conditions, these models show only a weak additional preference for the correctly reasoned response.
In contrast, reasoning models have an average social susceptibility of only $5.70\%$, while their verification edge reaches $23.08\%$. Even under the $1C3W$ condition, where three peers support the incorrect response, reasoning models maintain an average accuracy of $67.38\%$. Verification edge is positive for all evaluated reasoning models, indicating that their decisions are less likely to follow an incorrect majority and that they are better able to distinguish correct from incorrect candidates based on reasoning content.

For both model families, the held-out $2C2W$ accuracies closely match the predicted $1/2+V$. The group-level deviations are $1.14$ and $-0.21$ percentage points for instruction-tuned and reasoning models, respectively, and the model-level mean absolute deviation is $1.10$ percentage points. This quantitative agreement supports the observable implication of the verification-aware decomposition, rather than only a qualitative correspondence. Consistent with their overall MAD gains, instruction-tuned models combine high $S$ with near-zero $V$, whereas reasoning models exhibit lower $S$ and substantially positive $V$. 

\section{Practical Guidelines for MAD}

Our analyses suggest that MAD should be used selectively rather than as a default inference stage. Its benefit depends on whether the initial group decision remains uncertain and whether the system can reliably verify peer evidence.

\paragraph{Guideline 1. Debate only under weak initial consensus, and stop early.}

Debate is most useful when the initial responses disagree. When independent samples already form a strong consensus, further interaction introduces little new evidence and may overturn an initially correct decision. A practical system should therefore initiate debate only for uncertain samples and terminate it once the group answer stabilizes.

\paragraph{Guideline 2. Use debate only with reliable verification signals.}

Theorem~\ref{thm:belief-drift} shows that social aggregation has no intrinsic truth direction. Debate may amplify an incorrect consensus when models cannot distinguish valid from flawed reasoning. MAD should therefore be used only when the participating models exhibit a reliable verification edge or when external verification signals are available, such as dedicated verifiers~\citep{zhang2025generative}, executable programs~\citep{li2025codeprm}, or task-specific feedback~\citep{yang2026lighthouse}. 

\paragraph{Experimental Setup.}
To evaluate the proposed guidelines, we apply Guideline~1 to standard MAD. In our five-agent setting, a decision is considered stable when at least $P$ agents produce the same answer. We return the initial majority vote for stable samples and run debate otherwise. During debate, we also terminate early and return the majority vote result once the same stability criterion is met. 
We select $P$ on a validation set, with the split and selected values reported in Appendix~C.1.
The resulting method is referred to as Selective MAD.
We compare it with Initial Majority Voting, Standard MAD, and Compute-Matched Majority Voting, which matches Selective MAD’s realized per-sample inference-token budget through additional independent sampling without interaction.

\paragraph{Results.}
Table~\ref{tab:selective-mad} first validates Guideline~1. Selective MAD outperforms Standard MAD on 12 of the 14 models while reducing tokens by 73.34\% on average, demonstrating that consensus-based routing effectively avoids unnecessary debate. The comparison with Majority Voting further supports Guideline~2. Among reasoning models with stronger verification ability, Selective MAD consistently matches or even outperforms Compute-Matched Majority Voting. The results are therefore consistent with reliable verification enabling debate to provide gains beyond independent aggregation. 

\begin{table}[t]
\centering
\small
\setlength{\tabcolsep}{2.5pt}
\begin{tabular}{lccccc}
\toprule
Model
& \makecell{Initial\\Majority}
& \makecell{CM\\Majority}
& \makecell{Standard\\MAD}
& \makecell{Selective\\MAD}
& \makecell{Tokens\\Saved} \\
\midrule
\multicolumn{6}{l}{\textit{Instruct models}} \\
Qwen2.5-1.5B
& 51.15 & \textbf{58.95} & 48.32 & 51.35 & 92.21 \\
Qwen2.5-3B
& 63.90 & \textbf{65.73} & 62.58 & 65.22 & 87.32 \\
Qwen2.5-7B
& 71.44 & \textbf{72.67} & 70.99 & 72.00 & 89.35 \\
Qwen2.5-32B
& 76.34 & 77.45 & 76.31 & \textbf{77.63} & 90.85 \\
Llama3.2-3B
& 56.59 & \textbf{64.02} & 52.16 & 56.94 & 54.59 \\
Mistral-7B
& 42.70 & \textbf{49.10} & 38.49 & 44.59 & 70.36 \\
Gemma2-2B
& 45.66 & \textbf{51.28} & 43.27 & 46.10 & 82.14 \\
\midrule
\multicolumn{6}{l}{\textit{Reasoning models}} \\
GLM4.5-106B
& 80.33 & 80.47 & 80.53 & \textbf{81.50} & 76.10 \\
GPT-120B
& 82.63 & 82.67 & 82.91 & \textbf{83.37} & 83.99 \\
Phi4-14B
& 75.80 & 76.50 & 81.26 & \textbf{81.36} & 51.26 \\
GPT-20B
& 80.74 & 81.26 & 81.86 & \textbf{82.13} & 71.03 \\
Qwen3-4B
& 67.81 & 69.97 & \textbf{79.34} & 79.00 & 38.99 \\
Qwen3-14B
& 74.99 & 77.04 & \textbf{82.72} & 82.67 & 64.11 \\
Qwen3-30B
& 74.69 & 76.98 & 82.48 & \textbf{83.20} & 74.39 \\
\bottomrule
\end{tabular}
\caption{
Accuracy and token savings (\%) on the six datasets.
CM-Majority uses the same token budget as Selective MAD.
Token savings are measured relative to Standard MAD.}
\label{tab:selective-mad}
\end{table}

Overall, a practical MAD system should consequently determine both whether a sample requires debate and whether reliable verification is available. When either condition is absent, retaining the initial ensemble decision is typically the more robust and economical choice. 
They are principles, not algorithms. These guidelines are not intended to outperform increasingly sophisticated ensembling methods, but rather to provide an initial characterization of when debate is likely to add meaningful value beyond initial independent aggregation.

\section{Related Work}
\label{sec:related}

\paragraph{Concerns about multi-agent debate.}
Recent work challenges the view that debate is the primary source of MAD’s gains. For example, ~\citep{smit2023mad, zhang2025ifmad} find that MAD often fails to outperform majority voting or compute-matched ensembling. ~\citep{estornell2024multi, becker2026stay, choi2026identity} show that debate can collapse toward prevailing opinions among similar agents, amplify majority errors or identity-induced biases, and drift from the original problem. Most closely related, ~\citep{choi2025debatevote} explicitly separate voting from debate. Using a Dirichlet–Compound–Multinomial model, they show that debate can form a belief martingale, while majority voting explains most observed gains. \textbf{We take this separation as a starting point rather than a contribution}. Building on their neutral baseline, we develop a verification-aware extension that models how agents transform peer answers and rationales into soft evidence. This yields an exact condition for truth-directed belief drift and provides an initial characterization of when debate can add meaningful value beyond independent aggregation.

\paragraph{Development of multi-agent debate.}
Multi-agent debate has advanced rapidly in recent years, giving rise to a broad range of methods that modify agent roles, interaction protocols, communication structures, and decision mechanisms. We organize these improvements according to whether they explicitly strengthen verification. One line restructures interaction without introducing an independent correctness signal, including role assignment~\citep{chan2023chateval}, divergent debate protocols~\citep{liang2024encouraging}, alternative decision rules~\citep{kaesberg-etal-2025-voting}, sparse communication topologies~\citep{li2024sparse,leong2025amas}, and anti-conformity aggregation~\citep{cui2026free}. A second line more directly strengthens verification through dimension-specific evaluation~\citep{feng2025mmad}, confidence-calibrated updating~\citep{zhu2026demystifying}, retrieval-grounded evidence~\citep{hu2025removal}, dedicated verifiers~\citep{zhang2025generative}, execution feedback~\citep{li2025codeprm}, and learned auditing of debate trajectories~\citep{he2026minority}. Our mechanism provides a unified lens for interpreting these approaches. Non-verification-oriented approaches primarily modulate the social dynamics of debate and the resulting influence among agents, whereas verification-oriented approaches determine the balance between correction inflow and correct-evidence loss. Gains beyond voting arise only when correction inflow outweighs both correct-evidence loss and adverse social influence.

\section{Conclusion}
\label{sec:conclusion}
This work asks when debate is likely to add meaningful value beyond majority voting. Across six datasets and seven model families, standard homogeneous MAD often increases consensus without reliably improving accuracy, with positive gains concentrated mainly in reasoning models. Our verification-aware framework explains this pattern by decomposing belief change into social aggregation, correction inflow, and correct-evidence loss, and provides an initial characterization of the conditions under which positive belief drift arises. Controlled experiments further show that reasoning models exhibit a stronger verification edge and lower social susceptibility than instruction-tuned models. Together, these findings suggest that reliable verification and weak initial consensus are key conditions for debate to outperform majority voting, supporting its selective use at inference time.

\section{Acknowledgments}
This research was supported by the National Natural Science Foundation of China (62676440) and the GMCC-SYSU Joint Lab for Smart Applications.

\bibliography{ref}

\end{document}